\documentclass{article}
\usepackage[T1]{fontenc}
\usepackage{graphicx,booktabs,amsmath,amssymb,hyperref}
\usepackage[preprint]{icml2027}
\hypersetup{pdfauthor={Rongze Chen, Xinyi Wang, Qiyuan Chen, Chunfu Jia},pdfsubject={Preprint},pdftitle={AsmScout: Learning What to Inspect in Assembly Code under an Evidence Budget}}
\makeatletter
\g@addto@macro\UrlBreaks{\do\a\do\b\do\c\do\d\do\e\do\f\do\0\do\1\do\2\do\3\do\4\do\5\do\6\do\7\do\8\do\9}
\makeatother

\usepackage{amsmath,amsfonts,bm}

\def\eqref#1{equation~\ref{#1}}

\def\1{\bm{1}}

\DeclareMathAlphabet{\mathsfit}{\encodingdefault}{\sfdefault}{m}{sl}
\SetMathAlphabet{\mathsfit}{bold}{\encodingdefault}{\sfdefault}{bx}{n}

\definecolor{TableAccent}{RGB}{235,243,248}
\icmltitlerunning{AsmScout: Learning What to Inspect in Assembly Code}
\begin{document}
\twocolumn[
\icmltitle{AsmScout: Learning What to Inspect\texorpdfstring{\\}{ }in Assembly Code under an Evidence Budget}
\begin{center}
{\large\bfseries Rongze Chen\qquad Xinyi Wang\qquad Qiyuan Chen\qquad Chunfu Jia}\par
\medskip
{\small\itshape Preprint}
\end{center}
\makeatletter
\global\icml@noticeprintedtrue
\makeatother

\icmlkeywords{Assembly code understanding, reinforcement learning, adaptive evidence acquisition, binary code similarity}
\vskip 0.3in
]

\begin{abstract}

A control-flow summary can identify the block that governs a loop's exit. Inspecting that block reveals the condition that ends the loop. AsmScout learns to follow such clues in assembly code, deciding what to inspect next and when to answer under an evidence budget. Across three model families, adding reinforcement learning to trajectory supervision improves binary code retrieval and budgeted reasoning. For Qwen2.5-Coder-7B, mean reciprocal rank rises from 0.2194 to 0.3355. On reasoning tasks, adaptive inspection outperforms a prescribed plan. Even when the model plans its own requests for each question, revising them as evidence arrives raises mean answer quality from 0.5325 to 0.6353 at the same evidence budget. The Qwen policy trained without tools leads on direct prediction, suggesting that finding relevant code and interpreting it are distinct skills.

\end{abstract}
\section{Introduction}

Understanding assembly requires more than interpreting the visible instructions. A short sequence can implement different behaviors depending on its control-flow context and the provenance of its operands. The decisive evidence may lie in a distant basic block, an external call, or a register dependency. Which view resolves the ambiguity depends on the question, and an observation can change what the model should inspect next.

Existing assembly models strengthen representations of supplied code \citep{codeart,nova,asmatune}, while studies of binary summarization and code understanding show the difficulty of recovering semantics from low-level representations \citep{binarysummary,howfar}. A complementary problem is how to acquire the facts needed for a particular question. Providing a longer listing does not itself direct attention to the decisive locations. Structured tools expose these facts, but effective use requires choosing the evidence type, its scope, and when to stop as the investigation unfolds.

\begin{figure*}[!t]
\centering
{\large\bfseries\color[HTML]{101C44}AsmScout: How a control-flow summary guides the next request\par}
\smallskip
\includegraphics[width=\linewidth]{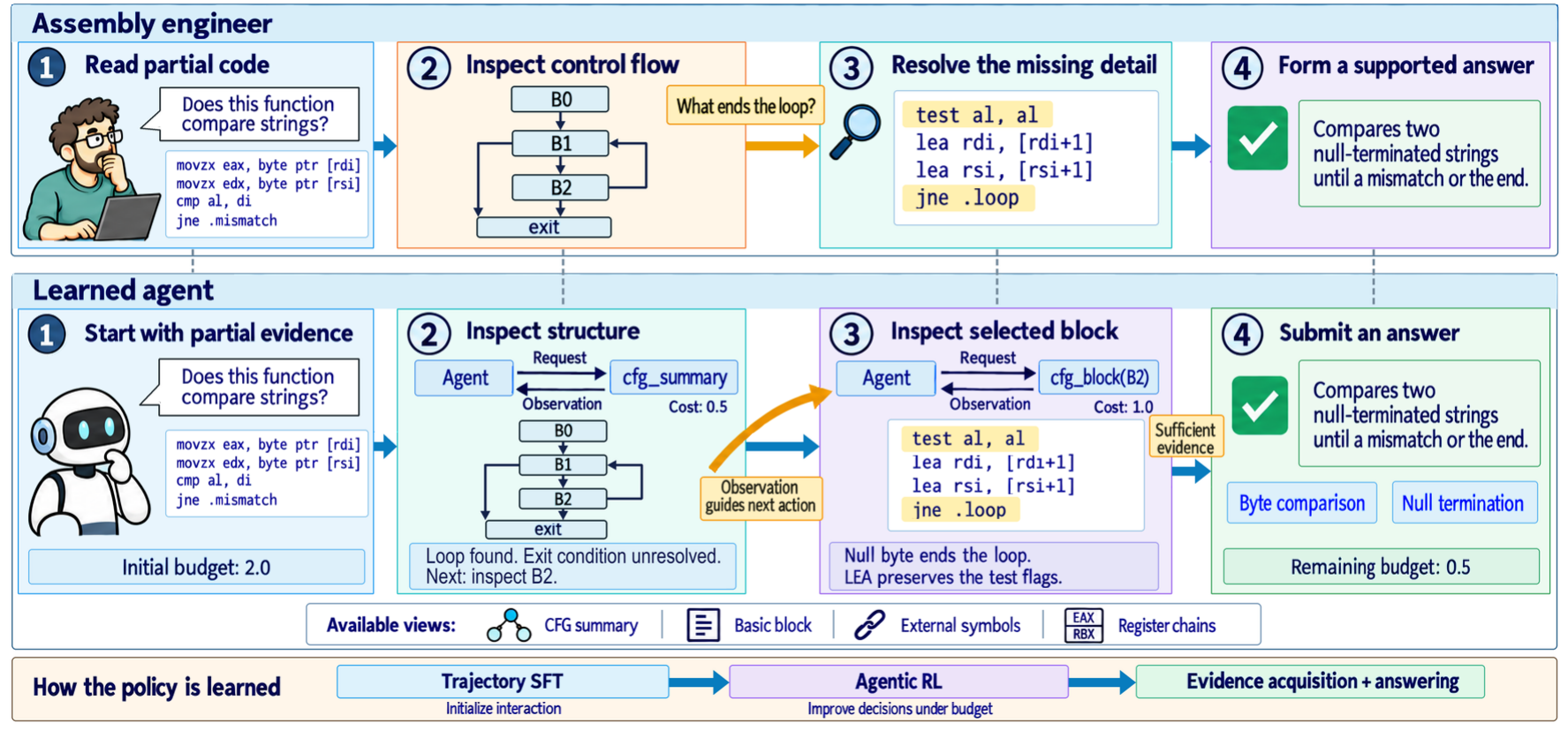}
\caption{A loop's exit condition is hidden in block B2. A control-flow graph (CFG) summary directs the policy to B2, where a null check resolves the question. The policy spends 1.5 of its 2.0 evidence units.}
\label{fig:investigation-workflow}
\end{figure*}

We introduce AsmScout, a framework that turns assembly understanding into budgeted program investigation (Figure~\ref{fig:investigation-workflow}). Starting from a question and a bounded assembly view, the policy requests scoped static evidence or submits an answer. Requests have explicit prices, and later choices condition on previous observations. Trajectory supervised fine-tuning (SFT) first teaches the model to issue valid evidence requests and produce evidence-grounded answers. Agentic reinforcement learning (RL) builds on this initialization to jointly optimize acquisition and answering using semantic quality, evidence use, and cost. This makes the investigation process itself a learning target, beyond interpreting a fixed input.

Across Qwen2.5-Coder, Qwen3, and DeepSeek-Coder, RL improves binary code similarity retrieval and budgeted semantic reasoning over the corresponding SFT models.

When should the model decide where to look? On Qwen2.5-Coder-7B, adaptive RL outperforms a policy trained to follow a prescribed plan on both tasks. Even when the same model chooses its own plan for each question, allowing it to revise requests after seeing evidence raises mean answer quality from 0.5325 to 0.6353 at the same evidence allowance. No-tool RL leads on direct prediction.

We make three contributions.

\begin{enumerate}
\item We formulate assembly understanding as budgeted acquisition of question-relevant program evidence, making selection, scope, and stopping explicit decisions.
\item We design a structured evidence environment and train a policy to acquire evidence and answer questions jointly through trajectory supervision and RL.
\item We show gains across three model families and use two static controls to test the value of choosing what to inspect as evidence arrives.
\end{enumerate}

\section{Related Work}

\textbf{Assembly representation and semantic modeling.} Representation learning supports binary similarity analysis using assembly context, control flow, and execution signals \citep{asm2vec,palmtree,jtrans,trex,pem}. Language supervision connects assembly representations to textual descriptions \citep{clap}, while Asm2Seq and CP-BCS generate binary function summaries \citep{asm2seq,cpbcs}. BinT5 and HexT5 recover semantic information from decompiled code \citep{decompiledsummarization,hext5}, while generative models produce higher-level program forms \citep{nova,llm4decompile}. ASMA-Tune aligns a structure-aware assembly encoder with an instruction-following language model \citep{asmatune}. Recent systems explore obfuscation-aware self-improvement, retrieval of similar code, and function-call-aware decompilation \citep{oasif,asmrag,refdecompile}. These methods improve representations or transformations of supplied programs. AsmScout instead learns which structured evidence to acquire for a question, at what scope, and when to stop.

\textbf{Tool use and adaptive evidence acquisition.} ReAct and Toolformer connect language-model reasoning with external actions \citep{react,toolformer}. Adaptive-RAG and Self-RAG condition retrieval on task difficulty or evolving information needs \citep{adaptive_rag,selfrag}. SPARKLE learns a separate retrieval policy through RL \citep{sparkle}, while AutoSearch trains agents to adapt search depth using intermediate answers \citep{autosearch}. SWE-agent structures interactions with a software environment through a dedicated interface \citep{sweagent}. Assembly investigation requires selecting heterogeneous program views rather than documents. AsmScout exposes these views as typed, scoped, and priced actions, enabling question-conditioned acquisition under an explicit budget.

\begin{figure*}[!t]
\centering
\includegraphics[width=\linewidth]{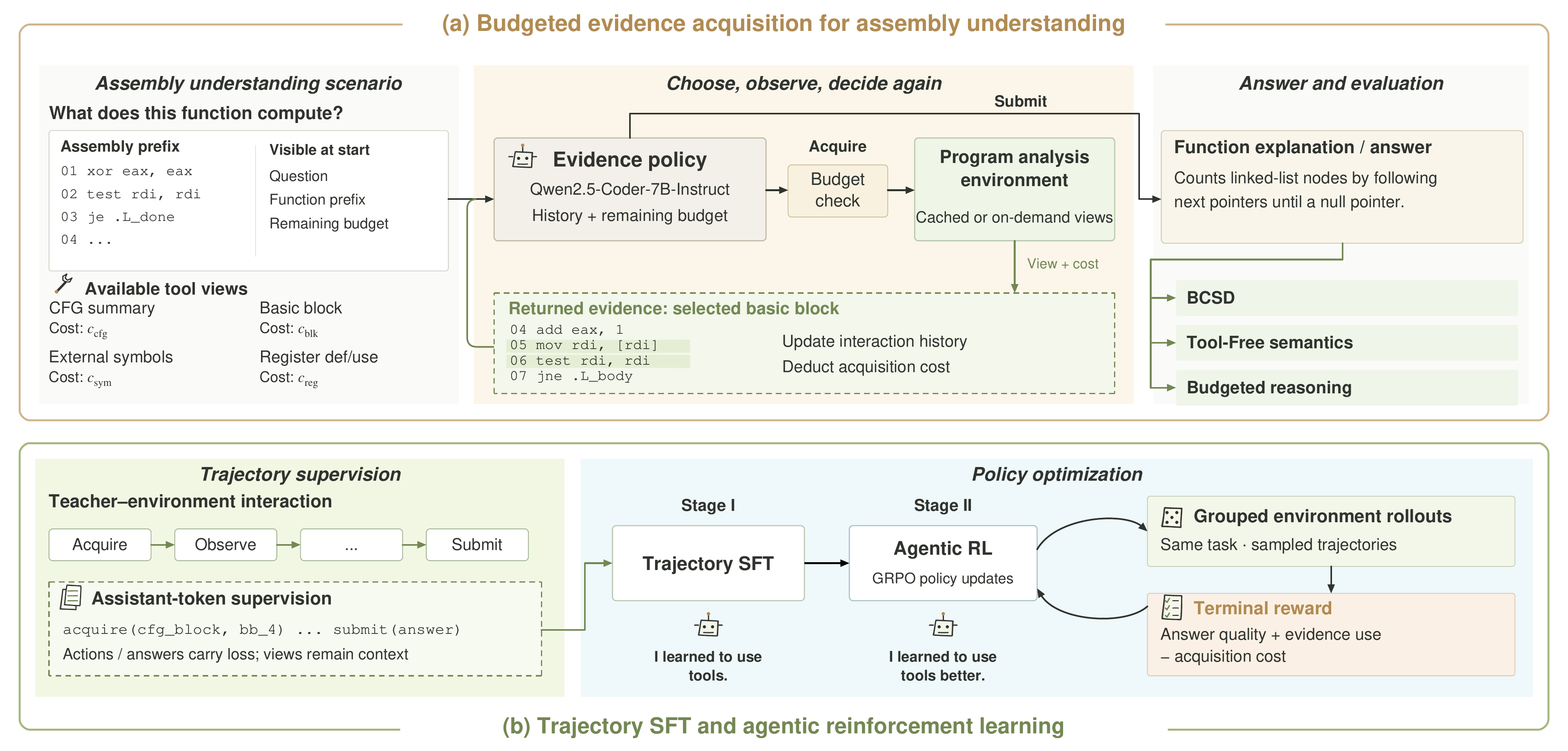}
\caption{The policy requests scoped evidence or submits an answer. Each observation updates the history and remaining budget. Teacher trajectories initialize the policy. Reinforcement learning then rewards answer quality and evidence use while penalizing acquisition cost.}
\label{fig:method-overview}
\end{figure*}
\textbf{Agentic learning for tool-mediated reasoning.} AgentTuning develops agent capabilities through instruction tuning on interaction trajectories \citep{agenttuning}. ToolRL studies reward design for tool selection and application \citep{toolrl}. ReTool learns to interleave reasoning with code execution \citep{retool}. AutoSearch learns adaptive retrieval depth \citep{autosearch}. CodeGym trains tool use in coding environments, while Agent Lightning separates execution from optimization \citep{codegym,agentlightning}. AsmScout builds on this learning paradigm to address a different decision space: selecting the type and scope of static program evidence, and deciding when it is sufficient to answer.

\section{AsmScout}

An observation can change which program view is most useful next. We train the policy to make these sequential decisions through trajectory supervision and agentic RL (Figure~\ref{fig:method-overview}).

\subsection{Budgeted evidence environment}

Given normalized assembly $x$ and question $q$, the initial observation $o_0$ contains $q$, a bounded assembly prefix, an evidence directory, operator schemas and prices, and budget $B$. Reference answers are withheld from the policy. An operator $k$ returns a static view $V_k(x,s)$ at scope $s$.

\begin{table}[t]
\caption{Evidence operators, request scopes and access prices.}
\label{tab:evidence}
\centering
\setlength{\tabcolsep}{2pt}
\begin{tabular*}{\linewidth}{@{\extracolsep{\fill}}llr@{}}
\toprule
Operator & Scope & Price \\
\midrule
\texttt{cfg\_summary} & Function & 0.5 \\
\texttt{cfg\_block} & Selected block & 1.0 \\
\texttt{external\_symbols} & Function or call site & 0.5 \\
\texttt{register\_chains} & Function & 0.7 \\
\bottomrule
\end{tabular*}
\end{table}

Table~\ref{tab:evidence} lists four deterministic views of the same program. A CFG summary gives global statistics and calls. A block exposes local instructions and control flow. External symbols reveal calls and immediate values. Register chains summarize definitions and uses heuristically (Appendix C). At step $t$ the policy acts from its history.
\begin{equation}
h_t=(o_0,a_0,o_1,\ldots,a_{t-1},o_t),\;
a_t\sim\pi_\theta(\cdot\mid h_t).
\end{equation}
An action requests evidence, $a_t=\operatorname{acquire}(k_t,s_t)$, or submits an answer, $a_t=\operatorname{submit}(\hat y)$. A valid request with price $c(k_t)$ within the remaining budget $b_t$ returns evidence and updates the allowance:
\begin{equation}
e_{t+1}=V_{k_t}(x,s_t),\;
b_{t+1}=b_t-c(k_t),\; b_0=B.
\end{equation}
Each $o_{t+1}$ contains the response and remaining-budget feedback. Over-budget requests are rejected before execution, enforcing the following bound for executed acquisitions $\mathcal I(\tau)$ in trajectory $\tau$:
\begin{equation}
C(\tau)=\sum_{t\in\mathcal I(\tau)}c(k_t)\leq B.
\end{equation}
Episodes allow at most six actions and five acquisitions. Tool-enabled protocols require at least one acquisition and allow submission before the budget is exhausted. Direct mode uses no tools. Adaptive investigation thus includes deciding when to stop. Within the hard budget limit, acquisition cost also enters the training reward (Section 3.3).

\subsection{Trajectory supervision}

Trajectory SFT teaches executable evidence requests and grounded answers. Tasks draw on ASMA-Tune's assembly-question resources \citep{asmatune}, primarily ordinary and obfuscated Juliet programs \citep{juliet}. A teacher uses reference summaries to generate adaptive demonstrations in the same environment. The filtered set contains 6,938 trajectories for Qwen2.5-Coder-7B-Instruct. Appendix E specifies the teacher, filtering criteria, and training-data composition.

We minimize next-token negative log-likelihood on assistant-generated requests and final answers. Turn-level masks exclude system instructions, user inputs, and tool observations, so observations condition later decisions without becoming prediction targets. This checkpoint initializes all three Qwen RL policies, which then train on a larger prompt pool.

\subsection{Cost-aware policy optimization}

RL connects acquisition decisions to semantic outcomes through a trajectory-level reward. Answer correctness supplies the primary signal. Grounding measures whether available program facts support important answer claims. Evidence utility measures whether acquired observations are used and provide sufficient, complementary support.

For a valid answer, the judge's quality and grounding grades map to $r_{\rm qual}(\tau)$ and $r_{\rm ground}(\tau)$, while $u_\tau$ measures evidence utility:
\begin{equation}
\begin{aligned}
R(\tau)=\operatorname{clip}_{[-1,1]}\big(&r_{\rm qual}(\tau)+r_{\rm ground}(\tau)+0.10 u_\tau/4\\
&-p_{\rm cost}(C(\tau))-P(\tau)\big).
\end{aligned}
\end{equation}
Here, $p_{\rm cost}$ is a progressive cost penalty, and $P$ penalizes invalid, duplicate, premature, unsupported, or contradictory behavior. Failed interactions receive deterministic negative rewards. Appendix E specifies grade mappings, cost penalties, and terminal-failure rewards.

For each task, we sample four trajectories and optimize the policy using GRPO with group-normalized terminal rewards \citep{deepseekmath}. The objective and KL regularization apply to model-generated tokens. Tool observations condition the policy but are masked from the loss. Under the default training budget of 6, five acquisitions cost at most 5 units, so $p_{\rm cost}$ supplies the incentive to conserve evidence. Smaller budgets directly constrain which requests the policy can make. Section~5.2 examines training with these tighter budgets. Following Agent Lightning \citep{agentlightningoriginal}, we separate execution from optimization. Appendix E gives the training settings.

\subsection{\texorpdfstring{Acquisition policies}{Acquisition policies}}

We train three Qwen policies from a shared SFT checkpoint. \textbf{Adaptive RL (A-RL)} chooses the type and scope of each request and when to answer from the evolving history. \textbf{Static-plan RL (S-RL)} learns to follow requests prescribed by a deterministic rule using the program directory and budget (Appendix E.4). Both start with 40 assembly lines and an evidence directory. \textbf{No-tool RL (N-RL)} answers directly from up to 1,200 lines from the head and tail.

A-RL and S-RL differ in who selects the requests and when. To test the role of timing, \textbf{PlanOnceFrozen} lets the trained A-RL checkpoint choose its own requests for each question. It commits to all types and scopes before seeing any returns, then uses the collected evidence to answer. \textbf{Full} uses the same checkpoint, question, initial view, and budget but can condition each request on earlier returns.

\section{Experimental Design}

\subsection{Evaluation questions and model comparisons}

We ask whether RL improves on imitation across model families, how the gains vary with the evidence budget, and what the policy gains from adapting to observations. For Qwen2.5-Coder-7B-Instruct \citep{qwen25coder}, A-RL, S-RL, and N-RL start from the same trajectory-SFT checkpoint (Section~3.4). We also compare SFT and RL for Qwen3-8B \citep{qwen3} and DeepSeek-Coder-6.7B \citep{deepseekcoder}, with Base and Instruct models as references. In both tool-enabled evaluations, A-RL, SFT, and initial models use adaptive acquisition (Appendix C). Tool-free prediction and general coding test how these gains transfer.

\subsection{Evidence-dependent evaluations}

\begin{table*}[!t]
\caption{BCSD retrieval (MRR, 500 candidates). Bold marks the best score in each family. AT denotes ASMA-Tune. For AT 7.2B, the Average column gives the published aggregate (0.2570).}
\label{tab:bcsd}
\centering
\setlength{\tabcolsep}{1.25pt}
\edef\PaperTableWidth{\the\linewidth}
\begin{tabular*}{\linewidth}{@{\extracolsep{\fill}}lcccccccc@{}}
\toprule
\textbf{Model} & \textbf{Binutils} & \textbf{Coreutils} & \textbf{Curl} & \textbf{ImageMagick} & \textbf{SQLite} & \textbf{OpenSSL} & \textbf{Putty} & \textbf{Average} \\
\midrule
\addlinespace[3pt]
\multicolumn{9}{l}{\textit{General-purpose reference}} \\
\addlinespace[1pt]
GPT-4-Turbo & 0.1900 & 0.1750 & 0.1910 & 0.1620 & 0.1690 & 0.2320 & 0.1740 & 0.1850 \\
\addlinespace[3pt]
\multicolumn{9}{l}{\textit{Qwen2.5-Coder}} \\
\addlinespace[1pt]
Base 7B & 0.0720 & 0.0760 & 0.0780 & 0.0720 & 0.0650 & 0.1010 & 0.0700 & 0.0760 \\
Instruct 7B & 0.1550 & 0.1059 & 0.1191 & 0.1347 & 0.0906 & 0.1469 & 0.1188 & 0.1244 \\
Instruct 14B & 0.2272 & 0.1792 & 0.2240 & 0.2258 & 0.1717 & 0.2464 & 0.2119 & 0.2123 \\
AT 7.2B & 0.2250 & 0.1938 & 0.2435 & 0.2448 & 0.1888 & 0.2676 & 0.2390 & 0.2570 \\
SFT 7B & 0.2260 & 0.1940 & 0.2300 & 0.2220 & 0.1940 & 0.2520 & 0.2180 & 0.2194 \\
\rlap{\color{TableAccent}\rule[-0.6ex]{\PaperTableWidth}{2.8ex}}\textbf{A-RL 7B} & \textbf{0.3472} & \textbf{0.2728} & \textbf{0.3417} & \textbf{0.3701} & \textbf{0.3411} & \textbf{0.4191} & \textbf{0.2564} & \textbf{0.3355} \\
\addlinespace[3pt]
\multicolumn{9}{l}{\textit{Qwen3}} \\
\addlinespace[1pt]
Base 8B & 0.0700 & 0.0620 & 0.0740 & 0.0470 & 0.0690 & 0.0950 & 0.0640 & 0.0687 \\
SFT 8B & 0.1490 & 0.1430 & 0.1520 & 0.1130 & 0.1340 & 0.1880 & 0.1420 & 0.1459 \\
\rlap{\color{TableAccent}\rule[-0.6ex]{\PaperTableWidth}{2.8ex}}\textbf{RL 8B} & \textbf{0.2250} & \textbf{0.1650} & \textbf{0.2270} & \textbf{0.2050} & \textbf{0.1920} & \textbf{0.2970} & \textbf{0.1780} & \textbf{0.2127} \\
\addlinespace[3pt]
\multicolumn{9}{l}{\textit{DeepSeek-Coder}} \\
\addlinespace[1pt]
Base 6.7B & 0.0500 & 0.0530 & 0.0520 & 0.0740 & 0.0370 & 0.0670 & 0.0470 & 0.0540 \\
Instruct 6.7B & 0.0748 & 0.0696 & 0.0833 & 0.0837 & 0.0656 & 0.0945 & 0.0747 & 0.0780 \\
V2-Lite Instruct 16B & 0.1075 & 0.0859 & 0.1088 & 0.1186 & 0.0862 & 0.1412 & 0.1070 & 0.1079 \\
AT 6.9B & 0.1143 & 0.1210 & 0.1090 & 0.1362 & 0.1010 & \textbf{0.1518} & 0.1628 & 0.1280 \\
SFT 6.7B & 0.1200 & 0.0904 & \textbf{0.1100} & 0.1016 & 0.0904 & 0.1376 & 0.1108 & 0.1087 \\
\rlap{\color{TableAccent}\rule[-0.6ex]{\PaperTableWidth}{2.8ex}}\textbf{RL 6.7B} & \textbf{0.1570} & \textbf{0.1690} & \textbf{0.1100} & \textbf{0.1710} & \textbf{0.1380} & 0.1430 & \textbf{0.2010} & \textbf{0.1556} \\
\bottomrule
\end{tabular*}
\end{table*}
\textbf{Binary code similarity retrieval (BCSD).} BCSD tests whether generated explanations preserve semantics useful for identifying matching functions. Following ASMA-Tune \citep{asmatune}, each model generates summaries of at most 96 words for query and candidate functions. Contriever-MSMARCO \citep{contriever} encodes these summaries for similarity ranking. Generation follows Section 3.4, with budget 6 for tool-enabled models. The SFT, A-RL, S-RL, and N-RL comparison varies the summary generator while fixing candidate pools, function correspondences, and the retriever. We report MRR with 500 candidates on the seven projects in Table~\ref{tab:bcsd}. Mean reciprocal rank (MRR) is the average reciprocal rank of the matching function across queries. AT denotes published ASMA-Tune results.

\textbf{Budgeted Assembly Reasoning.} We evaluate semantic answering under a fixed evidence allowance. This evaluation and Tool-Free Assembly Understanding use a separately constructed Juliet C/C++ benchmark \citep{juliet}, with source functions partitioned before task generation. They share a confirmation pool of 100 source functions, yielding 200 compiled-variant tasks for budgeted reasoning. Each model answers the same tasks at budgets 1, 2, 3, and 5, following Section 3.4, the operator prices in Table~\ref{tab:evidence}, and limits of six actions and five acquisitions. S-RL executes its complete budget-specific frozen plan before answering (Appendix E).

Qwen3.5-122B-A10B-FP8 grades semantic answer quality from 0 to 4; division by four gives a score in $[0,1]$. We average over 200 tasks per budget and weight budgets 1, 2, 3, and 5 equally. Failed answers remain in the denominator with score zero.

DeepSeek-V4.1-Flash-1017 (DeepSeek) and GLM-5.3-Flash independently rescore the generated answers using the same quality scale. Resource measurements report mean student-token use and weighted evidence cost per task, together with median recorded inference latency (Appendix~\ref{app:additional-results}).

\subsection{Complementary capability evaluations}

\textbf{Tool-Free Assembly Understanding.} This evaluation measures direct semantic prediction from the supplied assembly. With tools disabled, models answer 700 tasks over normalized x86-64 assembly from the shared confirmation pool: 200 CWE classifications, 200 direct-call target sets, 200 conditional-branch mnemonic sets, and 100 O2-to-O0 source-function matches. References derive from source labels or deterministic static analysis and are withheld from models. Classification and matching use accuracy, and call-target and branch prediction use set F1. We report each subtask score and the task-count-weighted composite:
\begin{equation}
S_{\mathrm{TF}}=\frac{2S_{\mathrm{CWE}}+2S_{\mathrm{call}}+2S_{\mathrm{branch}}+S_{\mathrm{map}}}{7}.
\end{equation}

\textbf{General code generation.} HumanEval \citep{humaneval} tests whether assembly specialization preserves general coding ability through function completion checked by unit tests. We report Pass@1 (\%) for each SFT/RL pair and the Qwen policies. Differences are expressed in percentage points, with full results provided in Appendix B.

Assembly scores are reported as fractions. Generation and scoring protocols are detailed in Appendix C, with aggregation, rounding, and effect-size conventions in Appendix D.

\section{Experimental Results}

\begin{figure*}[!t]
\centering
\includegraphics[width=\linewidth]{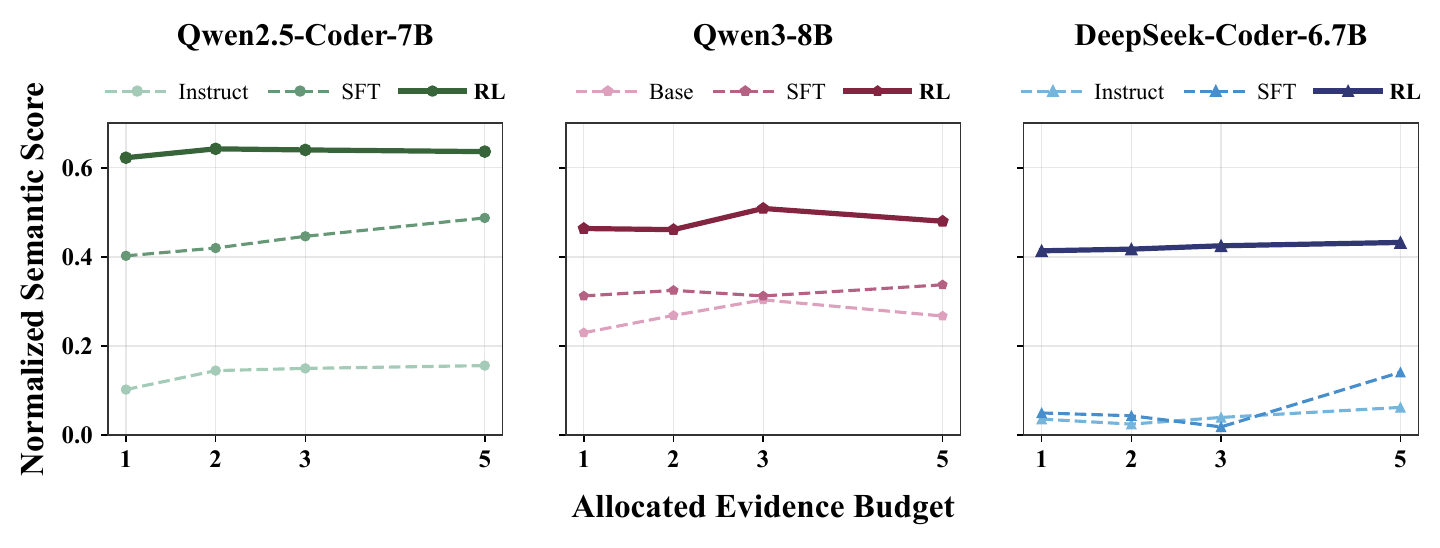}
\caption{Budgeted Assembly Reasoning across three model families. Solid lines show RL (A-RL for Qwen2.5), and dashed lines show Base/Instruct and SFT. Scores are normalized semantic ratings. The budget axis represents evidence allowances rather than realized execution costs.}
\label{fig:budgeted-results}
\end{figure*}
\begin{table*}[!t]
\caption{Tool-Free Assembly Understanding. Bold indicates the best performance within each model family. Weighted reports the task-count-weighted composite, and Map Acc. reports O2-to-O0 source-function matching accuracy.}
\label{tab:b08}
\centering
\setlength{\tabcolsep}{2pt}
\edef\PaperTableWidth{\the\linewidth}
\begin{tabular*}{\linewidth}{@{\extracolsep{\fill}}lccccc@{}}
\toprule
\textbf{Model} & \textbf{CWE Acc.} & \textbf{Call F1} & \textbf{Branch F1} & \textbf{Map Acc.} & \textbf{Weighted} \\
\midrule
\addlinespace[3pt]
\multicolumn{6}{l}{\textit{Qwen2.5-Coder}} \\
\addlinespace[1pt]
Instruct 7B & 0.2400 & 0.8775 & 0.8533 & 0.3700 & 0.6160 \\
SFT 7B & 0.2900 & 0.8313 & 0.8228 & 0.5700 & 0.6369 \\
\rlap{\color{TableAccent}\rule[-0.6ex]{\PaperTableWidth}{2.8ex}}\textbf{A-RL 7B} & 0.3400 & 0.8877 & 0.8131 & \textbf{0.6800} & 0.6802 \\
S-RL 7B & 0.3100 & 0.8192 & 0.8335 & 0.5900 & 0.6451 \\
N-RL 7B & \textbf{0.4400} & \textbf{0.8956} & \textbf{0.9115} & 0.6500 & \textbf{0.7349} \\
\addlinespace[3pt]
\multicolumn{6}{l}{\textit{Qwen3}} \\
\addlinespace[1pt]
Base 8B & 0.1350 & 0.8939 & 0.8415 & 0.5500 & 0.6130 \\
SFT 8B & 0.2300 & \textbf{0.9137} & 0.8850 & 0.5900 & 0.6639 \\
\rlap{\color{TableAccent}\rule[-0.6ex]{\PaperTableWidth}{2.8ex}}\textbf{RL 8B} & \textbf{0.2900} & 0.8802 & \textbf{0.9256} & \textbf{0.6200} & \textbf{0.6874} \\
\addlinespace[3pt]
\multicolumn{6}{l}{\textit{DeepSeek-Coder}} \\
\addlinespace[1pt]
Instruct 6.7B & 0.1400 & 0.7499 & 0.6466 & 0.2200 & 0.4704 \\
SFT 6.7B & \textbf{0.1800} & 0.8576 & 0.7163 & \textbf{0.2800} & 0.5411 \\
\rlap{\color{TableAccent}\rule[-0.6ex]{\PaperTableWidth}{2.8ex}}\textbf{RL 6.7B} & \textbf{0.1800} & \textbf{0.8952} & \textbf{0.7575} & 0.2500 & \textbf{0.5593} \\
\bottomrule
\end{tabular*}
\end{table*}
\subsection{Cross-family learning gains}

\textbf{Agentic RL improves retrieval and budgeted reasoning over SFT in all three model families.} On BCSD (Table~\ref{tab:bcsd}), Qwen2.5-Coder-7B improves from 0.2194 to 0.3355 MRR (52.92\% relative). The corresponding relative gains for Qwen3 and DeepSeek are 45.78\% and 43.17\%, respectively. Gains span all seven projects for both Qwen families and six projects with one tie for DeepSeek.

Mean Budgeted Assembly Reasoning scores increase from 0.4391 to 0.6353 for Qwen2.5, from 0.3219 to 0.4784 for Qwen3, and from 0.0634 to 0.4222 for DeepSeek (Appendix A, Table~\ref{tab:s10}). These improvements complement the retrieval gains, showing that RL improves semantic answering as well as the retrieval utility of generated summaries.

\subsection{Performance across evidence budgets}

\textbf{On Budgeted Assembly Reasoning, RL at budget 1 exceeds SFT at budget 5 in every family.} The comparisons are 0.6225 versus 0.4875 for Qwen2.5, 0.4638 versus 0.3375 for Qwen3, and 0.4138 versus 0.1413 for DeepSeek (Appendix A, Table~\ref{tab:s10}). Increasing the supervised policy's allowance alone therefore does not close the gap to RL.

\begin{table}[t]
\caption{Qwen2.5 policy comparison. Free and Budget denote tool-free and budgeted scores. HE is HumanEval Pass@1 (\%).}
\label{tab:policy}
\centering\edef\PaperTableWidth{\the\linewidth}
\setlength{\tabcolsep}{2pt}
\begin{tabular*}{\linewidth}{@{\extracolsep{\fill}}lrrrr@{}}
\toprule
Policy & MRR & Free & Budget & HE \\
\midrule
\rlap{\color{TableAccent}\rule[-0.6ex]{\PaperTableWidth}{2.8ex}}\textbf{A-RL} & \textbf{0.3355} & 0.6802 & \textbf{0.6353} & 75.61 \\
S-RL & 0.2541 & 0.6451 & 0.5775 & \textbf{81.71} \\
N-RL & 0.1520 & \textbf{0.7349} & 0.5350 & 78.66 \\
SFT & 0.2194 & 0.6369 & 0.4391 & 76.22 \\
\bottomrule
\end{tabular*}
\end{table}

\begin{table*}[!t]
\caption{Two static controls and four reward ablations on Budgeted Assembly Reasoning. Full is A-RL. Each judge scores the same 200 tasks at four budgets. Original denotes Qwen3.5-122B-A10B-FP8, DS DeepSeek, and GLM GLM-5.3-Flash. Tokens and weighted evidence cost are per-task means.}
\label{tab:investigation-controls}
\centering
\begin{tabular*}{\linewidth}{@{\extracolsep{\fill}}llrrrrr@{}}
\toprule
\textbf{Method} & \textbf{Request selection} & \textbf{Original} & \textbf{DS} & \textbf{GLM} & \textbf{Tokens} & \textbf{Cost} \\
\midrule
S-RL & Prescribed by rule & 0.5775 & 0.5425 & 0.5578 & 3776.45 & 2.1210 \\
PlanOnceFrozen & By model, in advance & 0.5325 & 0.5619 & 0.5634 & 4196.76 & 1.9950 \\
\textbf{Full} & By model, step by step & \textbf{0.6353} & \textbf{0.6406} & \textbf{0.7197} & 5431.95 & 2.0846 \\
\midrule
QualityOnly & By model, step by step & 0.5066 & 0.5003 & 0.3538 & 7254.13 & 2.6025 \\
NoGrounding & By model, step by step & 0.5481 & 0.5513 & 0.7022 & 3223.36 & 2.1800 \\
NoUtility & By model, step by step & 0.6272 & 0.5150 & 0.7019 & 5466.14 & 2.1181 \\
NoCost & By model, step by step & 0.6203 & 0.5594 & 0.7059 & 6893.45 & 2.4961 \\
\bottomrule
\end{tabular*}
\end{table*}
Under the original judge, Qwen2.5 peaks at budget 2 and Qwen3 at 3, while DeepSeek improves across the tested range (Figure~\ref{fig:budgeted-results}). For Qwen2.5, increasing the budget from 2 to 5 changes scores by at most 0.02, with the direction varying by judge (Table~\ref{tab:tight-budget}).

\textbf{Training with tighter budgets preserves most of the gain over SFT.} TightBudgetFull samples budgets uniformly from $\{1,2,3,5\}$ during training. It scores 0.6135 on average, compared with 0.6353 for Full and 0.4391 for SFT under the original judge. It spends 4.4\% less on evidence than Full and produces valid answers at every test budget on all 200 tasks. Appendix~\ref{app:additional-results} gives the training settings and per-budget results.

\subsection{Tool-free assembly understanding}

\textbf{RL also improves tool-free semantic prediction across model families.} The composite increases from SFT to adaptive RL in all three families (Table~\ref{tab:b08}). A-RL attains the highest source-function mapping score, 0.6800, among all evaluated models.

\subsection{General coding performance}

\textbf{General coding performance is largely retained relative to SFT.} HumanEval Pass@1 changes by -0.61 and -1.35 percentage points for Qwen2.5 and Qwen3, respectively, while DeepSeek remains at 71.95\%. Appendix B provides the full results.

\subsection{Adaptive evidence acquisition}

\textbf{Does adaptive acquisition beat a prescribed plan?} We first compare policies trained separately from the same Qwen initialization. S-RL learns to use a prescribed sequence of views, whereas A-RL selects its own requests as the investigation unfolds. A-RL improves BCSD MRR from 0.2541 to 0.3355 and reasoning quality from 0.5775 to 0.6353 (Table~\ref{tab:policy}). It leads S-RL and N-RL on all seven retrieval projects and at all four reasoning budgets (Appendix A).

On reasoning tasks, A-RL spends less on evidence than S-RL (2.0846 versus 2.1210 units per task, Table~\ref{tab:investigation-controls}). The gain of 0.0578 thus comes with a 1.7\% reduction in mean evidence cost. All three judges rank the adaptive policy higher.

\textbf{Would choosing a plan for each question suffice?} The first comparison leaves open whether the model could select equally useful views from the question and initial listing alone. We therefore use the trained A-RL checkpoint in two ways. PlanOnceFrozen chooses every request before the first observation. Full can defer the choice of a block until it sees which branches the preceding request reveals. Holding the evidence allowance fixed, Full raises mean quality from 0.5325 to 0.6353. DeepSeek and GLM also favor Full by 0.0787 and 0.1563, respectively (Table~\ref{tab:investigation-controls}).

\textbf{How does an observation change the next request?} In Figure~\ref{fig:policy-example}, both plans reveal \texttt{fgetws} and \texttt{system}. Full then inspects \texttt{bb\_22}, recognizes a buffer capacity check, and identifies a command-execution risk that the frozen plan misses. In a separate intervention at the same decision state, revealing the first observation leads to \texttt{cfg\_block} at \texttt{bb\_22}. Masking it leads to a function-level \texttt{cfg\_summary}.

\begin{figure*}[!t]
\centering
\newcommand{\TraceRevision}[1]{#1}
\begingroup
\setlength{\fboxsep}{5pt}
\setlength{\fboxrule}{0.5pt}
\definecolor{TraceFullBorder}{RGB}{72,120,136}
\definecolor{TraceFullFill}{RGB}{242,248,249}
\definecolor{TracePlanBorder}{RGB}{130,139,151}
\definecolor{TracePlanFill}{RGB}{247,248,250}
\definecolor{TraceControlBorder}{RGB}{173,183,193}
\small
\noindent
\fcolorbox{TraceFullBorder}{TraceFullFill}{%
\begin{minipage}[t][110pt][t]{\dimexpr0.485\linewidth-2\fboxsep-2\fboxrule\relax}
\TraceRevision{%
\textbf{(a) Full: observation replay}\par\smallskip
\texttt{external\_symbols(function)}\par
Returns: \texttt{fgetws}, \texttt{system}\par
\centerline{$\downarrow$}
\texttt{cfg\_block(bb\_22)}\par
Evidence: buffer-capacity check\par
\texttt{cmp rax, 0x1; jbe INSTR74}\par
\vfill
\begin{minipage}[t][30pt][t]{\linewidth}
\raggedright
\hrule height 0.3pt\smallskip
\textbf{Answer}\par
Identifies command-execution risk.\par
\end{minipage}}
\end{minipage}}\hfill
\fcolorbox{TracePlanBorder}{TracePlanFill}{%
\begin{minipage}[t][110pt][t]{\dimexpr0.485\linewidth-2\fboxsep-2\fboxrule\relax}
\TraceRevision{%
\textbf{(b) PlanOnceFrozen}\par\smallskip
Plan fixed before tool outputs:\par
\texttt{cfg\_summary(function)}\par
\texttt{external\_symbols(function)}\par\smallskip
The fixed plan is executed without revision.\par
\vfill
\begin{minipage}[t][30pt][t]{\linewidth}
\raggedright
\hrule height 0.3pt\smallskip
\textbf{Answer}\par
Mentions command execution and stack-canary protection, but omits command-injection risk.\par
\end{minipage}}
\end{minipage}}
\par\smallskip
\noindent\fcolorbox{TraceControlBorder}{white}{%
\begin{minipage}{\dimexpr\linewidth-2\fboxsep-2\fboxrule\relax}
\TraceRevision{%
\textbf{(c) Separate same-state control}\par\smallskip
\begin{tabular}{@{}l@{\quad}c@{\quad}l@{}}
Visible observation & $\rightarrow$ & \texttt{cfg\_block(bb\_22)} \\
Masked observation & $\rightarrow$ & \texttt{cfg\_summary(function)}
\end{tabular}\par}
\end{minipage}}
\endgroup

\caption{Recorded investigation traces on a CWE-78 task at budget 3,
starting from 40 of 90 assembly lines. Tool outputs and answer descriptions
are abbreviated. The separate observation intervention tests the next-action
choice at the same decision state. Appendix~\ref{app:recorded-cases}
provides case details and resource measurements.}
\label{fig:policy-example}
\end{figure*}
\textbf{Rewarding evidence use improves answer quality.} Full outperforms all four adaptive reward ablations under all three judges (Table~\ref{tab:investigation-controls}). Compared with QualityOnly, Full raises quality from 0.5066 to 0.6353 while using 25.1\% fewer student tokens and spending 19.9\% less on evidence. Removing the cost penalty increases both quantities.

NoGrounding uses the fewest tokens but scores below Full. With the retriever and candidates fixed, Full also leads QualityOnly and NoCost on BCSD (0.3355 versus 0.2774 and 0.3051 MRR), independently of semantic judges (Appendix~\ref{app:additional-results}).

A second trace in Appendix~\ref{app:recorded-cases} illustrates how the reward can affect the route to the same answer. QualityOnly inspects two setup blocks before requesting external symbols. Full requests the symbols first, then checks the control-flow summary. Both identify the same risk, spending 2.5 and 1.0 evidence units, respectively.

\textbf{Policy rankings reverse on direct prediction.} N-RL leads the Qwen policies on CWE accuracy and the tool-free composite (0.7349 versus 0.6802 for A-RL). S-RL and N-RL also exceed A-RL on HumanEval. 

\section{Discussion and Limitations}

An observation can help answer a question in two ways. It can supply a missing fact, or it can tell the model where to look for that fact. In Figure~\ref{fig:investigation-workflow}, the control-flow summary locates the block that governs the loop exit. Only the instructions in that block reveal the null check. The usefulness of the summary thus depends on what the policy does next. This gives a concrete reason to train the sequence of requests jointly with the final answer.

The two static controls clarify why the timing of a request matters. A prescribed plan can ensure that a policy sees a control-flow summary, but the rule has already selected which block to inspect. A question-conditioned plan can target a block using the initial listing. If the summary reveals that the exit lies elsewhere, only the adaptive policy can use that information to redirect its next request. The change of action in Figure~\ref{fig:policy-example} illustrates this dependence on an observation. Table~\ref{tab:investigation-controls} shows how this flexibility translates into answer quality across tasks. The original judge favors S-RL among the two static alternatives, while DeepSeek and GLM favor PlanOnceFrozen. All three prefer Full to both. The advantage of adaptive execution therefore holds across two different ways of deciding what to inspect in advance.

A small budget makes each choice consequential. One unit buys a detailed view of a single block or both a control-flow summary and a list of external symbols (Table~\ref{tab:evidence}). Across all three families, RL at budget 1 outperforms SFT at budget 5. The reward comparisons also show why access to the same choices can yield different results. QualityOnly can revise its plan at every step, yet it spends more on evidence than Full and produces less useful answers on average.

These results complement approaches such as ASMA-Tune \citep{asmatune} that align program structure with semantics. A model may interpret a supplied listing accurately yet struggle to find the relevant part of a larger program. The reversal between N-RL and A-RL across the direct and interactive tasks shows why it is useful to evaluate both abilities. Testing only direct prediction would favor a different policy from the one that produces the most useful summaries for retrieval.

The results apply to the static views in Table~\ref{tab:evidence} and the access protocols in Section~3.4. The planning comparison fixes the evidence allowance. Actual token use and latency depend on the trajectory (Table~\ref{tab:investigation-controls} and Appendix~\ref{app:additional-results}). Our reasoning tasks cover compiled variants of Juliet functions. Extending this evaluation to larger programs and dynamic execution traces would test how well the learned choices transfer when evidence spans functions or depends on runtime state.

\section{Conclusion}

AsmScout trains assembly models to decide what to inspect, where to look, and when to answer. Across three model families, RL improves both retrieval and budgeted reasoning over trajectory supervision. In the Qwen comparison, adaptive acquisition outperforms a separately trained policy following prescribed requests on both tasks. On budgeted reasoning, all three judges also favor letting the same model revise its own plan as evidence arrives. Together, these results show the value of learning to use one program fact to decide which fact to seek next.

\clearpage
\section*{Impact Statement}
This work studies how language models select evidence to interpret assembly code. Better program comprehension may support software maintenance and defensive analysis. It can also lower the effort required to analyze code without authorization. Automated interpretations may omit relevant behavior. We encourage use on authorized systems and independent verification of claims before relying on them in practice.

\clearpage
\appendix
\onecolumn

\clearpage
\section{Detailed retrieval and budgeted reasoning results}

\subsection{Project-level acquisition-policy comparison}

Table~\ref{tab:policy-projects} breaks down the shared-initialization Qwen2.5-Coder-7B comparison by project. A-RL exceeds SFT, S-RL, and N-RL on each of the seven projects, extending the aggregate policy comparison in Section 5.5. All four policies use the summary-generation protocol in Appendix C.2.

\begin{table}[htbp]
\caption{BCSD policy comparison on Qwen2.5-Coder-7B-Instruct (MRR, 500 candidates). Bold indicates the best value in each column.}
\label{tab:policy-projects}
\begin{center}
\setlength{\tabcolsep}{1.25pt}
\edef\PaperTableWidth{\the\linewidth}
\begin{tabular*}{\linewidth}{@{\extracolsep{\fill}}lcccccccc@{}}
\toprule
\textbf{Policy} & \textbf{Binutils} & \textbf{Coreutils} & \textbf{Curl} & \textbf{ImageMagick} & \textbf{SQLite} & \textbf{OpenSSL} & \textbf{Putty} & \textbf{Average} \\
\midrule
\rlap{\color{TableAccent}\rule[-0.6ex]{\PaperTableWidth}{2.8ex}}\textbf{A-RL} & \textbf{0.3472} & \textbf{0.2728} & \textbf{0.3417} & \textbf{0.3701} & \textbf{0.3411} & \textbf{0.4191} & \textbf{0.2564} & \textbf{0.3355} \\
S-RL & 0.2434 & 0.2002 & 0.2689 & 0.2464 & 0.2428 & 0.3742 & 0.2032 & 0.2541 \\
N-RL & 0.1463 & 0.1099 & 0.1541 & 0.1171 & 0.1577 & 0.2323 & 0.1469 & 0.1520 \\
SFT & 0.2260 & 0.1940 & 0.2300 & 0.2220 & 0.1940 & 0.2520 & 0.2180 & 0.2194 \\
\bottomrule
\end{tabular*}
\end{center}
\end{table}

\subsection{Budgeted Assembly Reasoning}

Table~\ref{tab:s10} reports all eleven models and policies at evidence budgets 1, 2, 3, and 5, together with their equal-weight mean. It complements the model-family curves in Figure~\ref{fig:budgeted-results} and includes S-RL and N-RL at every budget. All conditions are evaluated on the same 200 tasks. N-RL scores 0.5350 at each of the four budgets.

\begin{table}[htb]
\caption{Budgeted Assembly Reasoning. Bold indicates the best performance within each model family. Mean reports the average across budgets 1, 2, 3, and 5. N-RL is evaluated without tools.}
\label{tab:s10}
\begin{center}
\setlength{\tabcolsep}{2pt}
\edef\PaperTableWidth{\the\linewidth}
\begin{tabular*}{\linewidth}{@{\extracolsep{\fill}}lccccc@{}}
\toprule
 & \multicolumn{4}{c}{\textbf{Allocated evidence budget}} & \multicolumn{1}{c}{\textbf{Equal weight}} \\
\cmidrule(lr){2-5}\cmidrule(lr){6-6}
\textbf{Model} & \textbf{1} & \textbf{2} & \textbf{3} & \textbf{5} & \textbf{Mean} \\
\midrule
\addlinespace[3pt]
\multicolumn{6}{l}{\textit{Qwen2.5-Coder}} \\
\addlinespace[1pt]
Instruct 7B & 0.1025 & 0.1450 & 0.1500 & 0.1563 & 0.1384 \\
SFT 7B & 0.4025 & 0.4200 & 0.4463 & 0.4875 & 0.4391 \\
\rlap{\color{TableAccent}\rule[-0.6ex]{\PaperTableWidth}{2.8ex}}\textbf{A-RL 7B} & \textbf{0.6225} & \textbf{0.6425} & \textbf{0.6400} & \textbf{0.6363} & \textbf{0.6353} \\
S-RL 7B & 0.5663 & 0.5775 & 0.5838 & 0.5825 & 0.5775 \\
N-RL 7B & 0.5350 & 0.5350 & 0.5350 & 0.5350 & 0.5350 \\
\addlinespace[3pt]
\multicolumn{6}{l}{\textit{Qwen3}} \\
\addlinespace[1pt]
Base 8B & 0.2300 & 0.2688 & 0.3038 & 0.2675 & 0.2675 \\
SFT 8B & 0.3125 & 0.3250 & 0.3125 & 0.3375 & 0.3219 \\
\rlap{\color{TableAccent}\rule[-0.6ex]{\PaperTableWidth}{2.8ex}}\textbf{RL 8B} & \textbf{0.4638} & \textbf{0.4613} & \textbf{0.5088} & \textbf{0.4800} & \textbf{0.4784} \\
\addlinespace[3pt]
\multicolumn{6}{l}{\textit{DeepSeek-Coder}} \\
\addlinespace[1pt]
Instruct 6.7B & 0.0363 & 0.0250 & 0.0400 & 0.0625 & 0.0409 \\
SFT 6.7B & 0.0500 & 0.0438 & 0.0188 & 0.1413 & 0.0634 \\
\rlap{\color{TableAccent}\rule[-0.6ex]{\PaperTableWidth}{2.8ex}}\textbf{RL 6.7B} & \textbf{0.4138} & \textbf{0.4175} & \textbf{0.4250} & \textbf{0.4325} & \textbf{0.4222} \\
\bottomrule
\end{tabular*}
\end{center}
\end{table}

\clearpage
\section{HumanEval results}

Table~\ref{tab:humaneval} reports HumanEval Pass@1 as percentages for the three model families and the Qwen policy variants. We compare corresponding SFT and RL models within each family and include the larger Instruct models and ASMA-Tune (AT) models as additional references. The shared-initialization Qwen policy comparison appears in Section 5.5.

\begin{table}[htb]
\caption{HumanEval Pass@1 (\%). Bold indicates the best performance within each model family. AT denotes the ASMA-Tune variant.}
\label{tab:humaneval}
\begin{center}
\setlength{\tabcolsep}{2pt}
\edef\PaperTableWidth{\the\linewidth}
\begin{tabular*}{\linewidth}{@{\extracolsep{\fill}}lc@{}}
\toprule
\textbf{Model / variant} & \textbf{Pass@1 (\%) $\uparrow$} \\
\midrule
\addlinespace[3pt]
\multicolumn{2}{l}{\textit{Qwen2.5-Coder}} \\
\addlinespace[1pt]
Instruct 7B & 79.88 \\
Instruct 14B & \textbf{89.60} \\
AT 7.2B & 80.50 \\
Trajectory SFT 7B & 76.22 \\
A-RL 7B & 75.61 \\
S-RL 7B & 81.71 \\
N-RL 7B & 78.66 \\
\addlinespace[3pt]
\multicolumn{2}{l}{\textit{Qwen3}} \\
\addlinespace[1pt]
Base 8B & \textbf{79.88} \\
SFT 8B & 78.66 \\
RL 8B & 77.31 \\
\addlinespace[3pt]
\multicolumn{2}{l}{\textit{DeepSeek-Coder}} \\
\addlinespace[1pt]
Instruct 6.7B & 78.66 \\
V2-Lite Instruct 16B & \textbf{81.10} \\
AT 6.9B & 61.00 \\
SFT 6.7B & 71.95 \\
RL 6.7B & 71.95 \\
\bottomrule
\end{tabular*}
\end{center}
\end{table}

\section{Task construction and evaluation protocols}

\subsection{Controlled assembly benchmark}

Tool-Free Assembly Understanding and Budgeted Assembly Reasoning use a separately constructed Juliet C/C++ benchmark. After excluding candidates matching historical training sources, we partition source functions into disjoint training, development, and confirmation sets before generating tasks. The two evaluations share a confirmation pool of 100 source functions, yielding 200 compiled-variant tasks for budgeted reasoning and 700 direct semantic tasks for tool-free understanding.

The tool-free tasks use normalized x86-64 assembly: 200 CWE classifications, 200 direct-call target sets, 200 conditional-branch mnemonic sets, and 100 O2-to-O0 source-function matches. References derive from source labels or deterministic static analysis. Models answer from the supplied assembly and task prompts, with tools disabled. Reference labels, source identities, and mapping answers are reserved for scoring.

\subsection{Evidence access and summary generation}

\textbf{Acquisition interface.} BCSD and Budgeted Assembly Reasoning use adaptive acquisition for A-RL, SFT, and initial models, a predetermined evidence plan for S-RL, and direct answering for N-RL. Tool-enabled models receive an assembly prefix and evidence directory, with at most six actions and five acquisitions. They complete at least one valid acquisition before submission. Section 3.4 defines the policy-specific initial views, and Appendix E.4 specifies the static plan.

\newpage

\textbf{BCSD summaries.} Each model generates a semantic summary of at most 96 words for each query and candidate function. Tool-enabled generation uses budget 6 for each function. Query and candidate functions, their correspondences, the 500-candidate pools, and Contriever-MSMARCO are fixed across the policy comparison. The retriever encodes the summaries and ranks candidates by similarity.

\textbf{Evidence environment.} Requests cost 0.5 for a CFG summary, 1.0 for a selected block, 0.5 for external symbols, and 0.7 for a register definition/use summary. Prices are denominated in evidence units. An unaffordable request is rejected before tool execution. Both precomputed and on-demand backends return static program views, with register views obtained through heuristic definition/use analysis.

\subsection{Generation and scoring}

\textbf{Tool-Free Assembly Understanding.} Generation uses temperature zero, disables the interface's explicit thinking mode, and requires fixed-format JSON. CWE classification and source-function matching use accuracy. Call-target and branch prediction use per-task set F1, averaged within each subtask. Set F1 is one when both the prediction and reference are empty. Generation failures and invalid or unparseable outputs receive zero and remain in the task denominator.

\textbf{Budgeted Assembly Reasoning.} The same 200 tasks are evaluated at each budget in $\{1,2,3,5\}$, with temperature zero and explicit thinking mode disabled. Qwen3.5-122B-A10B-FP8 grades final-answer semantic quality on a 0--4 scale, using the question, reference answer, final answer, acquired evidence, and initially visible assembly. The task score is the grade divided by four. Operational errors, missing or invalid final answers, protocol failures, and invalid judge outputs receive zero and remain in the denominator.

\section{Aggregation and reporting conventions}

\textbf{Composite scores.} Tool-Free Assembly Understanding uses task-count weights $2/7$, $2/7$, $2/7$, and $1/7$ for CWE, call targets, branches, and source-function matching, respectively (Section 4.3). Budgeted Assembly Reasoning averages scores over the same 200 tasks at each budget, then takes the equal-weight mean of the four budget scores.

\textbf{BCSD averages.} The Qwen AT average of 0.257 is taken from ASMA-Tune. The DeepSeek RL average of 0.1556 is the arithmetic mean over the seven projects.

\textbf{Precision and comparisons.} Half-up rounding gives four decimal places for assembly scores and two for HumanEval percentages. Effect sizes use unrounded values: assembly differences are in score units, relative gains in percent of the baseline, and HumanEval differences in percentage points.

\section{Training and policy implementation}

\subsection{Training data and teacher trajectories}

Training tasks draw on ASMA-Tune's assembly-question resources, primarily ordinary and obfuscated Juliet programs. Questions address function behavior, control and data semantics, and security properties. Qwen3.5-397B-A17B-FP8 uses the student's evidence environment and reference summaries to generate adaptive demonstrations. Filtering for termination, interaction format, acquisition count, and answer length retains 6,938 trajectories.

The 52,440 unique prompt IDs are split with seed 42 into 47,196 RL-training and 5,244 validation prompts. Of the SFT demonstration IDs drawn from this pool, 6,239 belong to the RL-training partition and 699 to validation. Final Tool-Free Assembly Understanding and Budgeted Assembly Reasoning results use the separate confirmation benchmark in Appendix C.1.

\newpage

\subsection{Trajectory supervision and model initialization}

The core policy base is Qwen2.5-Coder-7B-Instruct. Its trajectory-SFT checkpoint is trained on the 6,938 demonstrations for two epochs and 110 optimizer updates. Each serialized trajectory contains a message sequence and a turn-level supervision mask. The loss applies to assistant-generated evidence requests and final answers. Tokens from system instructions, user inputs, and tool observations are masked from the loss and serve as conditioning context.

A-RL, S-RL, and N-RL all start from this shared Qwen checkpoint. Qwen3-8B and DeepSeek-Coder-6.7B each have a corresponding SFT/RL pair, with adaptive acquisition in their RL stage. The initial reference models are Qwen2.5-Coder-7B-Instruct, Qwen3-8B Base, and DeepSeek-Coder-6.7B-Instruct, used in both the assembly and code evaluations.

\subsection{RL optimization and interaction settings}

\textbf{Optimization.} The five RL runs use seed 11, with one run per policy or model-family condition. Each run uses 80 rollout iterations, 64 prompts per rollout batch, and four sampled trajectories per prompt. The global optimization batch size is 64, and each run records 320 optimizer updates. GRPO uses a clipping threshold of 0.2 and a KL-loss coefficient of 0.02. Adam uses learning rate $5\times10^{-6}$, cosine decay to zero, a 3\% warmup fraction, weight decay 0.1, and $(\beta_1,\beta_2)=(0.9,0.98)$.

\textbf{Rollouts and resources.} Rollout temperature is 0.8, with maximum context and response lengths of 6,144 and 1,024 tokens. Each run uses four actor GPUs and four rollout GPUs. Qwen3.5-122B-A10B-FP8 provides the training grades used by the reward in Appendix E.5.

\textbf{Training interaction.} RL uses evidence budget 6.0, with at most six actions and five successful acquisitions per episode. Adaptive and static-plan protocols expose the first 40 assembly lines and an evidence directory, require at least one acquisition, and include no worked example in the prompt. N-RL uses Direct mode with up to 1,200 assembly lines selected from the head and tail, with evidence tools disabled.

\subsection{Static-plan construction and execution}

The static strategy, \texttt{ranked\_v1}, constructs a deterministic plan from the current assembly and its static evidence directory before any observations arrive. Candidate requests are ordered as follows:

\begin{enumerate}
\item A function-level CFG summary.
\item Function-level external symbols.
\item External symbols at the first call site, if one is present.
\item The middle basic block in directory order, if present.
\item The final basic block, if distinct from the middle block.
\item Function-level register chains.
\end{enumerate}

The planner traverses this list in order, selecting each candidate that fits the remaining budget until it reaches five acquisitions or the end of the list. It skips unaffordable candidates and continues to consider later entries.

During training, the plan is stored in sample metadata and shown in the system prompt. S-RL generates the prescribed requests and the final answer, while the environment checks each request against the plan. During Budgeted Assembly Reasoning evaluation, a controller executes the complete plan for the current budget before requesting the final answer. In both stages, evidence types and scopes remain fixed independently of returned observations.

\newpage

\subsection{Semantic grading and reward computation}

\textbf{Judge inputs.} The training judge receives the question, reference answer, model answer, and evidence available under the policy interface: acquired observations for tool policies and visible assembly for Direct mode. Its instructions prioritize program evidence when that evidence is more complete than the reference. In addition to answer quality, it grades grounding and evidence utility on a 0--4 scale.

\textbf{Grounding.} This grade measures support for important answer claims. Grade 4 requires direct support for all such claims; 3 allows limited cautious inference; 2 mixes supported facts with unsupported guesses; 1 indicates that most key claims lack support; and 0 indicates a direct conflict with the evidence.

\textbf{Evidence utility.} This grade measures whether acquired observations contribute to the answer. Grade 4 requires multiple necessary, complementary observations supporting the conclusion; 3 resolves the core functionality; 2 supports only part of the answer; 1 largely repeats information already apparent in the prompt; and 0 indicates no acquisition, unused evidence, or irrelevant evidence. In Direct mode, quality and grounding are graded from the visible assembly. Evidence utility and acquisition cost are zero.

\textbf{Grade mappings.} Quality grades 0 through 4 map, respectively, to rewards of $-1.00$, $-0.60$, $-0.10$, $0.55$, and $1.00$. Grounding grades use adjustments of $-0.30$, $-0.20$, $-0.05$, $0.05$, and $0.10$, in the same order. Evidence utility contributes $0.10u_\tau/4$. For total acquisition cost $C$, the progressive penalty is

\begin{equation}
p_{\rm cost}(C)=\min\!\left\{0.15,\;0.04\left[\max(C-0.5,0)\right]^{1.5}\right\}.
\end{equation}

All acquisitions consume the environment budget. The reward cost penalty applies above 0.5 evidence units and grows to a cap of 0.15. The combined reward for a valid submitted answer is clipped to $[-1,1]$.

\textbf{Terminal failures.} Truncation, consecutive illegal actions, and other invalid-answer terminations receive $-1.0$. The terminal reward is $-0.8$ when the budget or action limit is exhausted without a submitted answer, and $-0.5$ when the judge fails.

\newpage

\section{Recorded investigation cases}
\label{app:recorded-cases}

\textbf{Observation-guided inspection.} Figure~\ref{fig:policy-example} uses a Juliet CWE-78 console-input task (identifier: \path{task_35f6ea9432743f8b85617f9a}). The O0 assembly contains 90 lines; both policies initially see the first 40 and the same evidence directory, at budget 3.0. Full's observation replay receives function-level external symbols and then requests \texttt{cfg\_block} at \texttt{bb\_22}. The block checks remaining buffer capacity, not command contents. Its answer identifies command-execution risk. PlanOnceFrozen preselects a function-level CFG summary followed by external symbols; its answer mentions execution and stack-canary protection but omits command-injection risk. The two sequences cost 1.5 and 1.0 evidence units and use 6,762 and 5,173 student tokens. Their GLM scores are 1.00 and 0.75, and DeepSeek scores 0.75 and 0.50.

The separate same-state intervention changes whether the first observation is visible before the next action. The visible condition selects \texttt{cfg\_block} at \texttt{bb\_22}; the masked condition selects function-level \texttt{cfg\_summary}. This local intervention tests dependence on the observation, while the matched multi-task comparison measures the benefit of adaptive execution.

\textbf{Reward-guided evidence use.} A second Juliet CWE-78 task concerns socket input passed to command execution (identifier: \path{task_c39266d47bd7065467ebcb57}). Both policies initially see 40 of 142 O0 assembly lines at budget 3. Full requests external symbols followed by a CFG summary, exposing \texttt{recv} and \texttt{system}. QualityOnly first inspects two setup blocks, \texttt{bb\_1} and \texttt{bb\_32}, before requesting the external symbols. Both answers identify injection risk. Full uses two acquisitions, 1.0 evidence unit, and 8,429 student tokens; QualityOnly uses three acquisitions, 2.5 evidence units, and 12,009 tokens. The case illustrates how focused evidence selection can preserve the relevant conclusion with fewer resources.

\section{Additional evaluation results}
\label{app:additional-results}

\subsection{Matched planning and independent evaluation}

PlanOnceFrozen uses Full's trained checkpoint and initial information to select tool types and scopes before execution. It then executes this fixed plan without adapting to returned observations. All conditions use the same 200 tasks from 100 source functions at each budget in $\{1,2,3,5\}$. Each judge assigns an integer quality grade from 0 to 4, which is divided by four to obtain the task score. Answer-protocol failures receive zero and remain in the task denominator. For each judge, scores are averaged over the task set at each budget and then equally across the four budgets. Table~\ref{tab:independent-full} reports the original and independent-judge scores alongside valid-answer rates.

\begin{table}[htbp]
\caption{Answer quality and valid-answer rate across the five comparison methods. DS and GLM denote DeepSeek and GLM-5.3-Flash.}
\label{tab:independent-full}
\begin{center}
\begin{tabular*}{\linewidth}{@{\extracolsep{\fill}}ccccc@{}}
\toprule
\textbf{Method} & \textbf{Original} & \textbf{DS} & \textbf{GLM} & \textbf{Valid (\%)} \\
\midrule
Full & 0.6353 & 0.6406 & 0.7197 & 99.25 \\
PlanOnceFrozen & 0.5325 & 0.5619 & 0.5634 & 97.38 \\
S-RL & 0.5775 & 0.5425 & 0.5578 & 98.63 \\
N-RL & 0.5350 & 0.5116 & 0.4725 & 85.13 \\
SFT & 0.4391 & 0.4234 & 0.4500 & 90.25 \\
\bottomrule
\end{tabular*}
\end{center}
\end{table}

\subsection{Resource measurements}

Table~\ref{tab:resources-full} reports student-token use, weighted evidence cost, and recorded inference latency. Tokens and cost are per-task means; latency is reported as a median. Evidence cost is the sum of the prices assigned to executed acquisitions.

\begin{table}[htbp]
\caption{Measured resources for the main comparison methods.}
\label{tab:resources-full}
\begin{center}
\begin{tabular*}{\linewidth}{@{\extracolsep{\fill}}cccc@{}}
\toprule
\textbf{Method} & \textbf{Student tokens} & \textbf{Evidence cost} & \textbf{Median latency (s)} \\
\midrule
Full & 5431.95 & 2.0846 & 1.0682 \\
PlanOnceFrozen & 4196.76 & 1.9950 & 0.7526 \\
S-RL & 3776.45 & 2.1210 & 0.4397 \\
N-RL & 2408.38 & 0.0000 & 0.5967 \\
SFT & 9685.76 & 1.9025 & 1.1588 \\
\bottomrule
\end{tabular*}
\end{center}
\end{table}

\newpage
\subsection{Reward controls}

The ablations retain the adaptive evidence interface. QualityOnly optimizes the answer-quality component; NoGrounding, NoUtility, and NoCost remove grounding, utility, and the acquisition-cost penalty, respectively. The complete reward follows the grade mappings, progressive penalty, and clipping specified in Appendix E.5. Table~\ref{tab:investigation-controls} reports answer quality and resource use for these controls. BCSD MRR is 0.3355 for Full, 0.2774 for QualityOnly, and 0.30514 for NoCost.

\subsection{Tighter-budget training}

TightBudgetFull samples its training budget uniformly from $\{1,2,3,5\}$, enabling budgets below the five-unit maximum acquisition cost. Both training conditions use seed 11. Evaluation follows the same fixed-budget protocol as Full. Across budgets, TightBudgetFull averages 0.6135, 0.6378, and 0.7122 under the original, DeepSeek, and GLM judges, respectively; Full averages 0.6353, 0.6406, and 0.7197. Mean evidence cost is 1.9936 for TightBudgetFull and 2.0846 for Full. Table~\ref{tab:tight-budget} separates changes in quality, evidence cost, and valid-answer rate at each budget.

\begin{table}[htbp]
\caption{Full and TightBudgetFull at each evaluation budget. Scores use the original, DeepSeek (DS), and GLM-5.3-Flash (GLM) judges.}
\label{tab:tight-budget}
\begin{center}
\begin{tabular*}{\linewidth}{@{\extracolsep{\fill}}ccccccc@{}}
\toprule
\textbf{Budget} & \textbf{Method} & \textbf{Original} & \textbf{DS} & \textbf{GLM} & \textbf{Cost} & \textbf{Valid (\%)} \\
\midrule
1 & Full & 0.6225 & 0.5675 & 0.6663 & 0.9825 & 97.50 \\
1 & TightBudgetFull & 0.5938 & 0.5775 & 0.6975 & 0.9745 & 100.00 \\
2 & Full & 0.6425 & 0.6500 & 0.7275 & 1.5785 & 99.50 \\
2 & TightBudgetFull & 0.6313 & 0.6238 & 0.7200 & 1.5000 & 100.00 \\
3 & Full & 0.6400 & 0.6825 & 0.7375 & 2.4650 & 100.00 \\
3 & TightBudgetFull & 0.6150 & 0.6775 & 0.7375 & 2.3500 & 100.00 \\
5 & Full & 0.6363 & 0.6625 & 0.7475 & 3.3125 & 100.00 \\
5 & TightBudgetFull & 0.6138 & 0.6725 & 0.6938 & 3.1500 & 100.00 \\
\bottomrule
\end{tabular*}
\end{center}
\end{table}


\begin{thebibliography}{39}
\providecommand{\natexlab}[1]{#1}
\providecommand{\url}[1]{\texttt{#1}}
\expandafter\ifx\csname urlstyle\endcsname\relax
  \providecommand{\doi}[1]{doi: #1}\else
  \providecommand{\doi}{doi: \begingroup \urlstyle{rm}\Url}\fi

\bibitem[Al-Kaswan et~al.(2023)Al-Kaswan, Ahmed, Izadi, Sawant, Devanbu, and
  van Deursen]{decompiledsummarization}
Al-Kaswan, A., Ahmed, T., Izadi, M., Sawant, A.~A., Devanbu, P., and van
  Deursen, A.
\newblock Extending source code pre-trained language models to summarise
  decompiled binaries.
\newblock In \emph{2023 IEEE International Conference on Software Analysis,
  Evolution and Reengineering (SANER)}, pp.\  260--271. IEEE, 2023.

\bibitem[Asai et~al.(2024)Asai, Wu, Wang, Sil, and Hajishirzi]{selfrag}
Asai, A., Wu, Z., Wang, Y., Sil, A., and Hajishirzi, H.
\newblock Self-rag: Learning to retrieve, generate, and critique through
  self-reflection.
\newblock In \emph{International conference on learning representations},
  volume 2024, pp.\  9112--9141, 2024.

\bibitem[Boland \& Black(2012)Boland and Black]{juliet}
Boland, T. and Black, P.~E.
\newblock Juliet 1.1 c/c++ and java test suite.
\newblock \emph{Computer}, 45\penalty0 (10):\penalty0 88--90, 2012.

\bibitem[Chen et~al.(2021)Chen, Tworek, Jun, Yuan, Pinto, Kaplan, Edwards,
  Burda, Joseph, Brockman, et~al.]{humaneval}
Chen, M., Tworek, J., Jun, H., Yuan, Q., Pinto, H. P. D.~O., Kaplan, J.,
  Edwards, H., Burda, Y., Joseph, N., Brockman, G., et~al.
\newblock Evaluating large language models trained on code.
\newblock \emph{arXiv preprint arXiv:2107.03374}, 2021.

\bibitem[Ding et~al.(2019)Ding, Fung, and Charland]{asm2vec}
Ding, S.~H., Fung, B.~C., and Charland, P.
\newblock {Asm2Vec}: Boosting static representation robustness for binary clone
  search against code obfuscation and compiler optimization.
\newblock In \emph{2019 ieee symposium on security and privacy (sp)}, pp.\
  472--489. IEEE, 2019.

\bibitem[Du et~al.(2026)Du, Gong, Ling, Liu, Shen, Yao, Xu, Shi, Yang, and
  Chen]{codegym}
Du, W., Gong, H., Ling, Z., Liu, K., Shen, L., Yao, X., Xu, Y., Shi, D., Yang,
  Y., and Chen, J.
\newblock Generalizable end-to-end tool-use rl with synthetic codegym.
\newblock In Vondrick, C., Hariharan, B., Raffel, C., Pinto, L., Yang, D., and
  Faust, A. (eds.), \emph{International Conference on Learning
  Representations}, volume 2026, pp.\  17733--17756, 2026.
\newblock URL
  \url{https://proceedings.iclr.cc/paper_files/paper/2026/file/1e4322fddd833f83c855660ac65e428d-Paper-Conference.pdf}.

\bibitem[Fang et~al.(2026)Fang, Meng, and Macdonald]{sparkle}
Fang, J., Meng, Z., and Macdonald, C.
\newblock {SPARKLE}: A structured and plug-and-play agentic retrieval policy
  for adaptive {RAG} models.
\newblock In Liakata, M., Moreira, V.~P., Zhang, J., and Jurgens, D. (eds.),
  \emph{Proceedings of the 64th Annual Meeting of the {A}ssociation for
  {C}omputational {L}inguistics (Volume 1: Long Papers)}, pp.\  38699--38719,
  San Diego, California, United States, July 2026. Association for
  Computational Linguistics.
\newblock ISBN 979-8-89176-390-6.
\newblock \doi{10.18653/v1/2026.acl-long.1793}.
\newblock URL \url{https://aclanthology.org/2026.acl-long.1793/}.

\bibitem[Feng et~al.(2026)Feng, Huang, Qu, Zhang, Qin, Zhong, Jiang, Chi, and
  Zhong]{retool}
Feng, J., Huang, S., Qu, X., Zhang, G., Qin, Y., Zhong, B., Jiang, C., Chi, J.,
  and Zhong, W.
\newblock Retool: Reinforcement learning for strategic tool use in llms.
\newblock In \emph{International Conference on Learning Representations},
  volume 2026, pp.\  37909--37926, 2026.

\bibitem[Feng et~al.(2025)Feng, Li, Shi, Zhu, and Che]{refdecompile}
Feng, Y., Li, B., Shi, X., Zhu, Q., and Che, W.
\newblock Ref decompile: relabeling and function call enhanced decompile.
\newblock \emph{arXiv preprint arXiv:2502.12221}, 2025.

\bibitem[Guo et~al.(2024)Guo, Zhu, Yang, Xie, Dong, Zhang, Chen, Bi, Wu, Li,
  et~al.]{deepseekcoder}
Guo, D., Zhu, Q., Yang, D., Xie, Z., Dong, K., Zhang, W., Chen, G., Bi, X., Wu,
  Y., Li, Y., et~al.
\newblock Deepseek-coder: when the large language model meets programming--the
  rise of code intelligence.
\newblock \emph{arXiv preprint arXiv:2401.14196}, 2024.

\bibitem[He et~al.(2026)He, Zhang, Zhou, Yang, Kang, Zhang, Qiu, Tsui, Xu, and
  Luo]{agentlightning}
He, Z., Zhang, S., Zhou, Z., Yang, Y., Kang, Y., Zhang, Y., Qiu, L.~K., Tsui,
  T.~Y., Xu, J., and Luo, C.
\newblock Agent lightning v1. 0: Towards harnessed agentic rl.
\newblock \emph{arXiv preprint arXiv:2608.17528}, 2026.

\bibitem[Hui et~al.(2024)Hui, Yang, Cui, Yang, Liu, Zhang, Liu, Zhang, Yu, Lu,
  et~al.]{qwen25coder}
Hui, B., Yang, J., Cui, Z., Yang, J., Liu, D., Zhang, L., Liu, T., Zhang, J.,
  Yu, B., Lu, K., et~al.
\newblock Qwen2.5-coder technical report.
\newblock \emph{arXiv preprint arXiv:2409.12186}, 2024.

\bibitem[Izacard et~al.(2021)Izacard, Caron, Hosseini, Riedel, Bojanowski,
  Joulin, and Grave]{contriever}
Izacard, G., Caron, M., Hosseini, L., Riedel, S., Bojanowski, P., Joulin, A.,
  and Grave, E.
\newblock Unsupervised dense information retrieval with contrastive learning.
\newblock \emph{arXiv preprint arXiv:2112.09118}, 2021.

\bibitem[Jeong et~al.(2024)Jeong, Baek, Cho, Hwang, and Park]{adaptive_rag}
Jeong, S., Baek, J., Cho, S., Hwang, S.~J., and Park, J.~C.
\newblock Adaptive-rag: Learning to adapt retrieval-augmented large language
  models through question complexity.
\newblock In \emph{Proceedings of the 2024 conference of the north american
  chapter of the association for computational linguistics: Human language
  technologies (volume 1: Long papers)}, pp.\  7036--7050, 2024.

\bibitem[Jiang et~al.(2025)Jiang, Wang, Liu, Xu, Tan, Zhang, and Babkin]{nova}
Jiang, N., Wang, C., Liu, K., Xu, X., Tan, L., Zhang, X., and Babkin, P.
\newblock Nova: Generative language models for assembly code with hierarchical
  attention and contrastive learning.
\newblock In \emph{International Conference on Learning Representations},
  volume 2025, pp.\  95905--95926, 2025.

\bibitem[Jin et~al.(2023)Jin, Larson, Yang, and Lin]{binarysummary}
Jin, X., Larson, J., Yang, W., and Lin, Z.
\newblock Binary code summarization: Benchmarking chatgpt/gpt-4 and other large
  language models.
\newblock \emph{arXiv preprint arXiv:2312.09601}, 2023.

\bibitem[Karbab(2026)]{asmrag}
Karbab, E.~B.
\newblock Asmrag: Llm-driven malware detection by retrieving functionally
  similar assembly code.
\newblock \emph{arXiv preprint arXiv:2604.23196}, 2026.

\bibitem[Li et~al.(2021)Li, Qu, and Yin]{palmtree}
Li, X., Qu, Y., and Yin, H.
\newblock Palmtree: Learning an assembly language model for instruction
  embedding.
\newblock In \emph{Proceedings of the 2021 ACM SIGSAC conference on computer
  and communications security}, pp.\  3236--3251, 2021.

\bibitem[Luo et~al.(2025)Luo, Zhang, He, Wang, Zhao, Li, Qiu, and
  Yang]{agentlightningoriginal}
Luo, X., Zhang, Y., He, Z., Wang, Z., Zhao, S., Li, D., Qiu, L.~K., and Yang,
  Y.
\newblock Agent lightning: Train any ai agents with reinforcement learning.
\newblock \emph{arXiv preprint arXiv:2508.03680}, 2025.

\bibitem[Pei et~al.(2020)Pei, Xuan, Yang, Jana, and Ray]{trex}
Pei, K., Xuan, Z., Yang, J., Jana, S., and Ray, B.
\newblock Trex: Learning execution semantics from micro-traces for binary
  similarity.
\newblock \emph{arXiv preprint arXiv:2012.08680}, 2020.

\bibitem[Qian et~al.(2025)Qian, Acikgoz, He, Wang, Chen, Hakkani-T{\"u}r, Tur,
  and Ji]{toolrl}
Qian, C., Acikgoz, E.~C., He, Q., Wang, H., Chen, X., Hakkani-T{\"u}r, D., Tur,
  G., and Ji, H.
\newblock {ToolRL}: Reward is all tool learning needs, 2025.
\newblock URL \url{https://arxiv.org/abs/2504.13958}.

\bibitem[Schick et~al.(2023)Schick, Dwivedi-Yu, Dess{\`\i}, Raileanu, Lomeli,
  Hambro, Zettlemoyer, Cancedda, and Scialom]{toolformer}
Schick, T., Dwivedi-Yu, J., Dess{\`\i}, R., Raileanu, R., Lomeli, M., Hambro,
  E., Zettlemoyer, L., Cancedda, N., and Scialom, T.
\newblock Toolformer: Language models can teach themselves to use tools.
\newblock \emph{Advances in neural information processing systems},
  36:\penalty0 68539--68551, 2023.

\bibitem[Shang et~al.(2024)Shang, Cheng, Chen, Zhang, Hu, Yu, Li, Zhang, and
  Yu]{howfar}
Shang, X., Cheng, S., Chen, G., Zhang, Y., Hu, L., Yu, X., Li, G., Zhang, W.,
  and Yu, N.
\newblock How far have we gone in binary code understanding using large
  language models.
\newblock In \emph{2024 IEEE International Conference on Software Maintenance
  and Evolution (ICSME)}, pp.\  1--12. IEEE, 2024.

\bibitem[Shao et~al.(2024)Shao, Wang, Zhu, Xu, Song, Bi, Zhang, Zhang, Li, Wu,
  et~al.]{deepseekmath}
Shao, Z., Wang, P., Zhu, Q., Xu, R., Song, J., Bi, X., Zhang, H., Zhang, M.,
  Li, Y., Wu, Y., et~al.
\newblock Deepseekmath: Pushing the limits of mathematical reasoning in open
  language models.
\newblock \emph{arXiv preprint arXiv:2402.03300}, 2024.

\bibitem[Su et~al.(2024)Su, Xu, Huang, Zhang, Ye, Huang, and Zhang]{codeart}
Su, Z., Xu, X., Huang, Z., Zhang, Z., Ye, Y., Huang, J., and Zhang, X.
\newblock Codeart: Better code models by attention regularization when symbols
  are lacking.
\newblock \emph{Proceedings of the ACM on Software Engineering}, 1\penalty0
  (FSE):\penalty0 562--585, 2024.

\bibitem[Sun et~al.(2026)Sun, Chong, Tu, Zhang, Zhang, Chai, Wang, Lin, Yin,
  and Zhao]{autosearch}
Sun, J., Chong, W., Tu, S., Zhang, Q., Zhang, Y., Chai, J., Wang, X., Lin, W.,
  Yin, G., and Zhao, D.
\newblock {AutoSearch}: Adaptive search depth for efficient agentic {RAG} via
  reinforcement learning.
\newblock In \emph{Findings of the Association for Computational Linguistics:
  ACL 2026}, pp.\  28059--28079, 2026.

\bibitem[Tan et~al.(2024)Tan, Luo, Li, and Zhang]{llm4decompile}
Tan, H., Luo, Q., Li, J., and Zhang, Y.
\newblock Llm4decompile: Decompiling binary code with large language models.
\newblock In \emph{Proceedings of the 2024 Conference on Empirical Methods in
  Natural Language Processing}, pp.\  3473--3487, 2024.

\bibitem[Taviss et~al.(2024)Taviss, Ding, Zulkernine, Charland, and
  Acharya]{asm2seq}
Taviss, S., Ding, S.~H., Zulkernine, M., Charland, P., and Acharya, S.
\newblock {Asm2Seq}: Explainable assembly code functional summary generation
  for reverse engineering and vulnerability analysis.
\newblock \emph{Digital Threats: Research and Practice}, 5\penalty0
  (1):\penalty0 1--25, 2024.

\bibitem[Wang et~al.(2022)Wang, Qu, Katz, Zhu, Gao, Qiu, Zhuge, and
  Zhang]{jtrans}
Wang, H., Qu, W., Katz, G., Zhu, W., Gao, Z., Qiu, H., Zhuge, J., and Zhang, C.
\newblock Jtrans: Jump-aware transformer for binary code similarity detection.
\newblock In \emph{Proceedings of the 31st ACM SIGSOFT international symposium
  on software testing and analysis}, pp.\  1--13, 2022.

\bibitem[Wang et~al.(2024)Wang, Gao, Zhang, Sha, Sun, Zhou, Zhu, Sun, Qiu, and
  Xiao]{clap}
Wang, H., Gao, Z., Zhang, C., Sha, Z., Sun, M., Zhou, Y., Zhu, W., Sun, W.,
  Qiu, H., and Xiao, X.
\newblock Clap: Learning transferable binary code representations with natural
  language supervision.
\newblock In \emph{Proceedings of the 33rd ACM SIGSOFT International Symposium
  on Software Testing and Analysis}, pp.\  503--515, 2024.

\bibitem[Wang et~al.(2025)Wang, Wang, Su, Wang, Chen, Liu, Liu, Li, Wang, Chen,
  et~al.]{asmatune}
Wang, X., Wang, J., Su, J., Wang, K., Chen, P., Liu, Y., Liu, L., Li, X., Wang,
  Y., Chen, Q., et~al.
\newblock Asma-tune: Unlocking llms' assembly code comprehension via
  structural-semantic instruction tuning.
\newblock In \emph{ECAI 2025: 28th European Conference on Artificial
  Intelligence 25-30 October 2025, Bologna, Italy-Including 14th Conference on
  Prestigious Applications of Intelligent Systems (PAIS 2025) Proceedings},
  pp.\  3968--3975. SAGE Publications 1 Oliver's Yard, 55 City Road, London,
  EC1Y 1SP, 2025.

\bibitem[Wang et~al.(2026)Wang, Chen, Wang, Chen, Liu, Li, and Jia]{oasif}
Wang, X., Chen, R., Wang, K., Chen, Q., Liu, Y., Li, X., and Jia, C.
\newblock Oasif: An efficient obfuscation-aware self-improving framework for
  llm-based assembly code instruction following and comprehension.
\newblock \emph{arXiv preprint arXiv:2606.29155}, 2026.

\bibitem[Xiong et~al.(2023)Xiong, Chen, Chen, Gao, Cheng, and Zhang]{hext5}
Xiong, J., Chen, G., Chen, K., Gao, H., Cheng, S., and Zhang, W.
\newblock {HexT5}: Unified pre-training for stripped binary code information
  inference.
\newblock In \emph{2023 38th IEEE/ACM International Conference on Automated
  Software Engineering (ASE)}, pp.\  774--786. IEEE, 2023.

\bibitem[Xu et~al.(2023)Xu, Xuan, Feng, Cheng, Ye, Shi, Tao, Yu, Zhang, and
  Zhang]{pem}
Xu, X., Xuan, Z., Feng, S., Cheng, S., Ye, Y., Shi, Q., Tao, G., Yu, L., Zhang,
  Z., and Zhang, X.
\newblock Pem: Representing binary program semantics for similarity analysis
  via a probabilistic execution model.
\newblock In \emph{Proceedings of the 31st ACM Joint European Software
  Engineering Conference and Symposium on the Foundations of Software
  Engineering}, pp.\  401--412, 2023.

\bibitem[Yang et~al.(2025)Yang, Li, Yang, Zhang, Hui, Zheng, Yu, Gao, Huang,
  Lv, Zheng, Liu, Zhou, Huang, Hu, Ge, Wei, Lin, Tang, Yang, Tu, Zhang, Yang,
  Yang, Zhou, Zhou, Lin, Dang, Bao, Yang, Yu, Deng, Li, Xue, Li, Zhang, Wang,
  Zhu, Men, Gao, Liu, Luo, Li, Tang, Yin, Ren, Wang, Zhang, Ren, Fan, Su,
  Zhang, Zhang, Wan, Liu, Wang, Cui, Zhang, Zhou, and Qiu]{qwen3}
Yang, A., Li, A., Yang, B., Zhang, B., Hui, B., Zheng, B., Yu, B., Gao, C.,
  Huang, C., Lv, C., Zheng, C., Liu, D., Zhou, F., Huang, F., Hu, F., Ge, H.,
  Wei, H., Lin, H., Tang, J., Yang, J., Tu, J., Zhang, J., Yang, J., Yang, J.,
  Zhou, J., Zhou, J., Lin, J., Dang, K., Bao, K., Yang, K., Yu, L., Deng, L.,
  Li, M., Xue, M., Li, M., Zhang, P., Wang, P., Zhu, Q., Men, R., Gao, R., Liu,
  S., Luo, S., Li, T., Tang, T., Yin, W., Ren, X., Wang, X., Zhang, X., Ren,
  X., Fan, Y., Su, Y., Zhang, Y., Zhang, Y., Wan, Y., Liu, Y., Wang, Z., Cui,
  Z., Zhang, Z., Zhou, Z., and Qiu, Z.
\newblock {Qwen3} technical report.
\newblock \emph{arXiv preprint arXiv:2505.09388}, 2025.

\bibitem[Yang et~al.(2024)Yang, Jimenez, Wettig, Lieret, Yao, Narasimhan, and
  Press]{sweagent}
Yang, J., Jimenez, C., Wettig, A., Lieret, K., Yao, S., Narasimhan, K., and
  Press, O.
\newblock Swe-agent: Agent-computer interfaces enable automated software
  engineering.
\newblock \emph{Advances in Neural Information Processing Systems},
  37:\penalty0 50528--50652, 2024.

\bibitem[Yao et~al.(2022)Yao, Zhao, Yu, Du, Shafran, Narasimhan, and
  Cao]{react}
Yao, S., Zhao, J., Yu, D., Du, N., Shafran, I., Narasimhan, K., and Cao, Y.
\newblock React: Synergizing reasoning and acting in language models.
\newblock \emph{arXiv preprint arXiv:2210.03629}, 2022.

\bibitem[Ye et~al.(2023)Ye, Wu, Ma, Zhang, Du, Liu, Ji, and Wang]{cpbcs}
Ye, T., Wu, L., Ma, T., Zhang, X., Du, Y., Liu, P., Ji, S., and Wang, W.
\newblock Cp-bcs: Binary code summarization guided by control flow graph and
  pseudo code.
\newblock In \emph{Proceedings of the 2023 Conference on Empirical Methods in
  Natural Language Processing}, pp.\  14740--14752, 2023.

\bibitem[Zeng et~al.(2024)Zeng, Liu, Lu, Wang, Liu, Dong, and
  Tang]{agenttuning}
Zeng, A., Liu, M., Lu, R., Wang, B., Liu, X., Dong, Y., and Tang, J.
\newblock {AgentTuning}: Enabling generalized agent abilities for {LLMs}.
\newblock In \emph{Findings of the Association for Computational Linguistics:
  ACL 2024}, pp.\  3053--3077, 2024.

\end{thebibliography}
\end{document}